\documentclass[11pt]{article}
\usepackage[preprint]{acl}
\usepackage{times}
\usepackage{latexsym}
\usepackage[T1]{fontenc}
\usepackage[utf8]{inputenc}
\IfFileExists{microtype.sty}{\usepackage{microtype}}{}
\usepackage{amsmath,amssymb}
\usepackage{graphicx,booktabs,array,tabularx,xspace}
\usepackage{tikz}
\usetikzlibrary{arrows.meta,positioning}
\definecolor{bhInk}{HTML}{172A3A}
\definecolor{bhBlue}{HTML}{21618A}
\definecolor{bhSlate}{HTML}{4B6272}
\definecolor{bhRule}{HTML}{CCD8E0}
\definecolor{bhAmber}{HTML}{9A4D00}
\newcommand{\grpo}{GRPO\xspace}

\newcommand{\pio}{\pi_{\mathrm{old}}}
\newcommand{\cB}{\mathcal{B}}
\newcommand{\cT}{\mathcal{T}}
\newcommand{\ptil}{\tilde{p}}
\newcommand{\asel}{A^{\mathrm{sel}}}
\newcommand{\agen}{A^{\mathrm{gen}}}

\title{Coverage Is Not Credit: Auditing Tool-Use Decisions and\\
Text Planning in Agentic Reinforcement Learning}
\author{\normalfont\large Peng~Shi, Shiyu~Tian, Jiajin~He, Tong~Guo, Tianyu~Chang, Shanshan~Li,\\[3pt]
\normalfont\large Zining~Chen, Zixin~Ding, Yafeng~Ma, Qinglin~Lu\\[3pt]
\normalfont\normalsize Tencent Inc.}
\hypersetup{
  pdftitle={Coverage Is Not Credit: Auditing Tool-Use Decisions and Text Planning in Agentic Reinforcement Learning},
  pdfauthor={Peng Shi, Shiyu Tian, Jiajin He, Tong Guo, Tianyu Chang, Shanshan Li, Zining Chen, Zixin Ding, Yafeng Ma, Qinglin Lu}
}

\begin{document}
\maketitle
\begin{abstract}
In agentic reinforcement learning, sampling a tool action does not guarantee it receives appreciable weight in the objective. We audit this gap at three granularities---the tool-use decision, the plan conditioned on the tool observation, and the instruction spans that describe each output---on a nine-panel product-layout task, where the agent decides after a first retrieval whether to retrieve again or stop before writing one description per panel. Standard GRPO and advantage amplification both fail to learn stopping (0 of 279 validation products), whereas constructed groups that force the legal action labels into each constructed group and change the advantage baseline, with planned trajectory counts held fixed, learn it on 47 of the same 279 products. Yet sampling those labels does not spread training weight: the late effective branch count by base weight is 1.02--1.15 across four layout runs, and falls from 1.816 to 1.373 in all four seeds on a text-only HotpotQA adaptation. Forced continuations separate selection from generation: preferred and non-preferred labels differ in return, but not in the quality of the panels they produce. Routing outcome feedback to the spans that specify a panel then improves the rendered panels, but the span weight $w$ governs a trade-off with that decision: $w=0.5$ lowers the low-panel rate by 3.86 points on 236 jointly scorable products yet eliminates stopping, while $w=0.1$ lowers it in all three seed-matched comparisons (mean 1.46 points) and retains stopping on 53--55 of 279 products. Blinded reviewers favour the low-weight grids in every seed (66.5\% mean non-tie preference; 540 product--seed pairs), and a second judge family also finds higher worst-panel scores in the original comparisons. Coverage is not credit: sampling, weighting, and outcome can come apart, so an audit must report all three---which tool-use decision is sampled, how the objective weights the plan it induces, and what the instruction spans achieve in the rendered output.
\end{abstract}

\begin{figure*}[t]
\centering
\definecolor{acPlan}{HTML}{22685D}
\begin{tikzpicture}[
  x=1mm,y=-1mm,font=\sffamily\fontsize{9}{10.2}\selectfont,text=bhInk,
  every node/.style={inner sep=0pt,outer sep=0pt,align=center},
  colhead/.style={anchor=west,font=\sffamily\bfseries\fontsize{9.5}{10.5}\selectfont},
  keytext/.style={font=\sffamily\fontsize{8.5}{9.8}\selectfont,text=bhSlate},
  signal/.style={anchor=west,align=left},
  rail/.style={draw=#1,line width=.75pt,line cap=round,line join=round},
  route/.style={rail=#1,-{Stealth[length=1.55mm,width=1.15mm]}},
  spanroute/.style={route=bhAmber,dash pattern=on 1.15pt off 1.55pt},
  tape/.style={rounded corners=1pt,draw=bhRule,fill=white,text=bhSlate!85,
    line width=.45pt,minimum height=5.25mm,font=\sffamily\fontsize{8.5}{10}\selectfont},
  active part/.style={draw=#1,fill=#1,text=white,line width=.65pt,
    font=\sffamily\bfseries\fontsize{8.5}{10}\selectfont}]
\path[use as bounding box] (0,0) rectangle (159,40.8);
\node[colhead] at (.7,2.2) {Constructed group (4\texttimes2)};
\node[colhead] at (55.8,2.2) {Credit source};
\node[colhead] at (93.1,2.2) {Token targets in one STOP rollout};
\draw[bhRule,line width=.55pt] (.7,4.8)--(158.6,4.8);

\fill[bhBlue!11] (37.0,5.75) rectangle (48.8,25.4);
\fill[acPlan!13] (11.55,21.65) rectangle (35.8,25.4);
\node[keytext,anchor=west] at (1.05,7.85) {Label};
\node[keytext] at (17.5,7.85) {Plan 1};
\node[keytext] at (29.8,7.85) {Plan 2};
\node[keytext,text=bhBlue] at (42.85,7.85) {\textbf{Mean}};
\draw[bhRule,line width=.45pt] (.8,9.85)--(48.8,9.85);
\foreach \code/\action/\yy in {i/{ADD $i$}/11.95,j/{ADD $j$}/15.80,
                                 k/{ADD $k$}/19.65,s/{\textbf{STOP}}/23.50}{
  \node[anchor=west] at (1.05,\yy) {\action};
  \node (ret-\code-1) at (17.5,\yy) {$R_{\code,1}$};
  \node (ret-\code-2) at (29.8,\yy) {$R_{\code,2}$};
  \node[text=bhBlue] at (42.85,\yy) {$\hat Q_{\code}$};
}
\node[signal] (sel) at (55.8,13.25) {\textcolor{bhBlue}{\textbf{Selection credit}}\\$u_s(\hat Q_s-V)/s_R$};
\node[signal] (gen) at (55.8,24.0) {\textcolor{acPlan}{\textbf{Generation credit}}\\$u_s(R_{s,1}-R_{s,2})/s_R$};
\node[signal] (loc) at (55.8,35.15) {\textcolor{bhAmber}{\textbf{Span credit} (optional)}\\Add $C_2/|I_2|$ per token};
\draw[rail=bhBlue] (48.6,10.55)--(50.0,10.55)--(50.0,25.05)--(48.6,25.05);
\draw[route=bhBlue] (50.0,17.8)--(52.1,17.8)|-([xshift=-.75mm]sel.west);
\draw[rail=acPlan] (ret-s-1.south)--(17.5,26.05)--(29.8,26.05)--(ret-s-2.south);
\draw[route=acPlan] (23.65,26.05)--(23.65,27.75)--(52.1,27.75)|-([xshift=-.75mm]gen.west);

\node[keytext] at (98.6,7.85) {Decision};
\node[keytext] at (111.0,7.85) {Tool};
\node[keytext] at (138.7,7.85) {Plan text};
\foreach \lane/\yy in {1/13.25,2/24.0,3/35.15}{
  \tikzset{decision appearance/.style={}}
  \ifnum\lane=1 \tikzset{decision appearance/.style={active part=bhBlue}}\fi
  \node[tape,decision appearance,minimum width=11.4mm] (decision-\lane) at (98.6,\yy) {STOP};
  \node[tape,draw=bhSlate!68,dash pattern=on 2.0pt off 1.5pt,minimum width=9.5mm]
    at (111.0,\yy) {obs.};
  \foreach \part/\xx/\ww/\txt in {0/124.0/11.4/Global,1/133.7/6.6/G1,
      2/141.1/6.6/G2,3/148.1/5.9/{\textellipsis},9/155.2/6.7/G9}{
    \tikzset{plan appearance/.style={}}
    \ifnum\lane=2 \tikzset{plan appearance/.style={active part=acPlan}}\fi
    \ifnum\lane=3 \ifnum\part=2 \tikzset{plan appearance/.style={active part=bhAmber}}\fi\fi
    \node[tape,plan appearance,minimum width=\ww mm] (text-\lane-\part) at (\xx,\yy) {\txt};
  }
}
\draw[route=bhBlue] ([xshift=1.1mm]sel.east)--(decision-1.west);
\draw[rail=acPlan] (118.3,21.3)--(118.3,20.1)--(158.55,20.1)--(158.55,21.3);
\draw[route=acPlan] ([xshift=1.1mm]gen.east)--(89.6,24.0)--(89.6,20.1)--(118.3,20.1);

\begin{scope}[shift={(7.6,35.1)}]
  \fill[bhAmber!20] (-1.7,-5.1) rectangle (1.7,-1.7);
  \draw[bhSlate,line width=.55pt] (-5.1,-5.1) rectangle (5.1,5.1);
  \foreach \v in {-1.7,1.7}{\draw[bhSlate,line width=.38pt] (\v,-5.1)--(\v,5.1) (-5.1,\v)--(5.1,\v);}
  \draw[bhAmber,line width=.8pt] (-1.7,-5.1) rectangle (1.7,-1.7);
  \node[text=bhAmber,font=\sffamily\bfseries\fontsize{7.5}{8.5}\selectfont] at (0,-3.4) {2};
  \coordinate (panel-two) at (0,-5.1);
\end{scope}
\node[signal] (score) at (17.3,35.15) {Plan 1's grid\\Judge score $s_2$};
\draw[spanroute] (panel-two)--(7.6,28.5)--(14.6,28.5)|-([xshift=-.7mm]score.west);
\draw[spanroute] ([xshift=1.0mm]score.east)--([xshift=-.75mm]loc.west);
\draw[spanroute] ([xshift=1.1mm]loc.east)--(89.6,35.15)--(89.6,30.0)--(141.1,30.0)--(text-3-2.north);
\end{tikzpicture}
\caption{\textbf{Three sources of credit for one rollout.} After the required
first retrieval, \textsc{stop} ($s$) keeps the first reference and \textsc{add}
fetches another; the first-turn reference is not forced and may differ across
trajectories. The table shows a constructed group: $R_{a,1},R_{a,2}$ are
continuation returns, $\hat Q_a$ their mean, and $V$ the group baseline.
Selection credit $(u_s/s_R)(\hat Q_s-V)$ is added at the decision token;
generation credit $(u_s/s_R)(R_{s,1}-R_{s,2})$ is spread over the plan tokens of
plan~1; optional span credit $C_2/|I_2|$ adds panel credit $C_2$ over the description
span $I_2$ of panel~2 (judge score $s_2$), and is not multiplied by $u_s$. Here $u_s=\tilde p_s/n_s$ and $s_R$ is the product-group scale. The
three rows show the token targets of this \textsc{stop} rollout: fill marks
credited tokens, and tool observations are masked from the policy loss.
Covering all four labels does not imply equal base masses $n_au_a=\tilde p_a$
(Section~\ref{sec:branch}).}
\label{fig:overview}
\end{figure*}
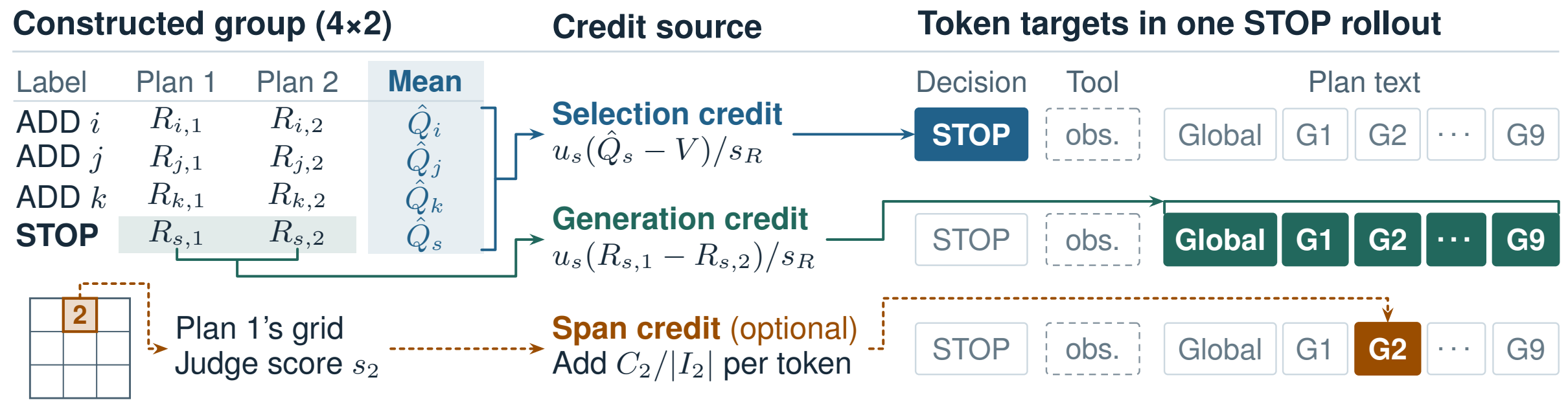

\section{Introduction}
\label{sec:intro}
A tool-using language agent \citep{jin2025searchr1,sun2026autosearch} must decide when it has enough information to proceed and how to use that information in its output. We study an e-commerce task in which the agent plans one $3\times3$ visual grid for a single product. After the required first retrieval, the agent decides whether to call the same tool for a second creative reference or stop, then writes a natural-language description for each panel. A frozen renderer executes the plan, so only the language policy is trained. A poor result could reflect an unnecessary call, a plan that fails to use a useful reference, or an instruction that the renderer did not realize; a group-relative advantage \citep{shao2024deepseekmath} is computed once per trajectory and applied to every output token, so it gives all three the same credit and does not tell them apart.

We ask two questions about credit assignment in this setting. First, how much training weight reaches an alternative to the action the policy prefers? Such alternatives are rarely sampled by the current policy, so we force them into some rollout groups to observe what training weight they would receive. Second, when outcome feedback is routed back to the words that specified an output, how do alignment and upstream tool use change? Counting sampled actions does not measure their objective weights.

Because the renderer is frozen and each rendered panel has a corresponding description, we can measure alignment at the panel level and route feedback to the text that requested that panel \citep{hao2023promptist,liang2024richhf}. This setting lets us trace credit across tool-use actions, plans conditioned on tool observations, and instruction spans within a plan (Figure~\ref{fig:overview}). To check the resulting text, we combine independent judges with blinded reviewers, since agreement between automated judges can reflect a shared scoring criterion rather than general quality \citep{zheng2023judging,panickssery2024llm}.

\paragraph{Our contributions.}
First, coverage is not credit: constructed groups that force all four legal action labels into a rollout group still leave their base training weights concentrated; the effective branch count is 1.02--1.15 in four layout runs and falls from 1.816 to 1.373 in all four seeds on a text-only HotpotQA adaptation. Second, the policy's preference lies in selection, not generation: under forced continuations, preferred and non-preferred labels differ in return, but the rate of low-scoring panels differs by less than 0.4 percentage points. Third, routing outcome feedback to the instruction spans that specify a panel improves the rendered grids, but the span weight $w$ trades off against the stopping decision: at $w=0.1$ the rate of low-scoring panels falls in all three seeds while stopping is retained on 53--55 of 279 products, and blinded reviewers favour the low-weight credited grids (66.5\% non-tie preference); a second judge family finds higher worst-panel scores. Together, these results show that an audit must measure which actions are sampled, how they are weighted, and what the resulting text achieves.

\section{Related Work}
\paragraph{Retrieval and stopping decisions.}
Search-R1 learns to interleave reasoning with search queries \citep{jin2025searchr1}; AutoSearch uses intermediate answers to learn how much retrieval is sufficient \citep{sun2026autosearch}. Our HotpotQA adaptation fixes the candidate menu to audit credit for stopping or retrieving, not to compare open-ended retrieval systems.

\paragraph{Group construction.}
GRPO estimates advantages from outcome differences among completions without a learned value function \citep{shao2024deepseekmath}. TreeRL and Tree-GRPO branch from shared prefixes \citep{hou2025treerl,ji2026tree}; TreePS-RAG estimates step advantages from descendant outcomes \citep{zhang2026treepsrag}; ARPO allocates rollouts based on entropy after tool calls \citep{dong2025arpo}. GiGPO groups existing rollouts retrospectively at repeated states \citep{feng2025gigpo}. We construct groups to cover labels at the second decision (stop or add) without requiring a shared prefix.

\paragraph{Coverage versus weight.}
Policy-gradient updates weight an action by its policy probability, a factor made explicit by expected policy gradients \citep{ciosek2018expected}; for softmax policies, updates for low-probability actions are correspondingly attenuated \citep{mei2020global}. Our base coefficient $\tilde p_a$ inherits this factor, so a label can be sampled yet receive little weight. We audit how much base weight in the objective each sampled label receives while holding the number of planned trajectories fixed, and measure weight concentration. It can occur even when rewards differ within a group, unlike the zero-advantage groups (identical returns and zero advantage) studied by \citet{liu2026effectiveness}.

\paragraph{Credit from rendered outputs.}
Process supervision \citep{uesato2022solving,lightman2023lets}, fine-grained human feedback \citep{wu2023fine}, and Monte Carlo segment credit \citep{guo2025spo} refine sequence-level feedback. Promptist trains prompt rewriting with image-level scores \citep{hao2023promptist}; StruPO uses scene-graph grounding to train local prompt edits \citep{ye2026strupo}; RichHF links visual mismatches to image regions and prompt words \citep{liang2024richhf}. We route each panel's score to the tokens of its description and test whether that credit changes the earlier retrieval decision. Reward overoptimization and judge-specific preferences motivate independent checks \citep{gao2023scaling,zheng2023judging,panickssery2024llm}. Following measurement theory \citep{xiao2023evaluation}, we separate a change of judge from a change in the construct being measured, and comparisons on fixed outputs from variation across training runs \citep{henderson2018deep,agarwal2021deep}.

\section{Agent and Credit Assignment}
\label{sec:setup}
\paragraph{Tool calls and text planning.}
The policy (Qwen3.5-9B) receives target product attributes and a table of creative references. It must select one candidate on the first turn. The environment then supplies an updated candidate table and the current coverage of product attributes. On the second turn, \textsc{stop} keeps the first reference, and \textsc{add} with a candidate label retrieves one more. The environment returns the selected layout specifications as a tool observation. The policy then writes a nine-panel JSON plan with natural-language descriptions grounded in the target product's facts. A frozen renderer executes the plan; only the language policy is trained. Because alignment is scored by comparing each description with the rendered panel, plan--panel agreement reflects both the text and its realization, not the text alone.

The reference library contains 2,806 layout clusters and 213 transferable attributes; Appendix~\ref{app:task} describes the reference graph, menu scoring and panel slots. We train on 2,580 products and validate on 279. Each 50-step run starts from a supervised policy; each step allocates eight trajectories to each of 16 products. The outcome $R$ aggregates alignment, retrieval utility and cost, predicted engagement, structural checks, and process terms such as a stopping heuristic. The alignment component uses per-panel similarity scores with a scalar reward coefficient of 0.5, distinct from the span weight $w$; the engagement component (coefficient 0.2) uses a separate model trained on aggregate click data. Both are model-based proxies. The early decision experiment and the later span experiment use different reward configurations, so absolute reward values are comparable only within an experiment. All span-credit comparisons use the same stopping-heuristic term (weight 0.15) and model-based plan--panel reward; within a comparison, the span weight $w$ is varied.

\paragraph{Between labels and within labels.}
Ordinary groups use the \grpo{} advantage: subtract the product-group mean from each return and divide by its standard deviation \citep{shao2024deepseekmath}. In the branching configuration, half of the product groups are allocated at the second decision to four legal labels (\textsc{stop} and three additions when available), with two continuations per label. The other groups sample freely. This keeps the number of planned trajectories fixed, although generated lengths and inference cost may differ across labels. The first retrieval is required, but its candidate is not forced across trajectories; since the second-turn menu depends on the first selection, the same second-turn label may denote different references in different trajectories. Our contrasts are therefore label-conditioned, not reference-conditioned.

Let $R_{aj}$ be the return of continuation $j$ under label $a$, $n_a$ the number of valid continuations, and $\hat Q_a$ their mean. A token probe in a representative group context estimates label probabilities, renormalized to $\ptil_a$ over the set of legal labels $\cB$; these $\ptil_a$ are the base coefficients applied in the update below. With $V=\sum_{a\in\cB}\ptil_a\hat Q_a$ and product-group scale $s_R=\mathrm{sd}(R)+10^{-6}$, the contrasts are
\begin{align}
 \asel_a &= (\hat Q_a-V)/s_R, \label{eq:vb}\\
 \agen_{aj} &= (R_{aj}-\bar R_{a,-j})/s_R. \label{eq:agen}
\end{align}
Here $\bar R_{a,-j}$ is the mean of the other continuations under label $a$, with $\bar R_{a,-j}=R_{aj}$ when $n_a=1$ so the generation contrast is zero. Each trajectory receives $u_a=\ptil_a/n_a$ times the selection advantage at its second decision token and $u_a$ times the generation advantage spread evenly over its planning tokens. The within-label baseline removes a shared label mean. Appendix~\ref{app:estimator} gives the fallback conventions.

\paragraph{Within a generated plan.}
A judge scores the alignment $s_c\in[0,100]$ of panel $c$ with its description. Using the moving mean $b$ and scale $d$ from preceding batches and a gate threshold $g$, define panel credit
\begin{equation}
 C_c=w\,\mathbf{1}\{|s_c-b|>g d\}\,
 \mathrm{clip}\!\left((s_c-b)/d,-3,3\right).
 \label{eq:cell}
\end{equation}
Here $d$ includes a positive floor. We map description offsets to valid token spans $I_c$, skipping span credit for a trajectory if mapping fails or fewer than three panels are usable. Let $A^0_{it}$ be the base advantage at token $t$ of trajectory $i$ (Equations~\ref{eq:vb}--\ref{eq:agen}, before span credit), and $M_i$ its valid output tokens. In the branching configuration, we minimize a clipped PPO loss \citep{schulman2017ppo}:
\begin{align}
 A_{it} &= A^0_{it}+\sum_{c:\,t\in I_{ic}} C_{ic}/|I_{ic}|, \notag\\
 \ell_{it} &= \min\{r_{it}A_{it},\,\bar r_{it}A_{it}\}, \notag\\
 \mathcal L &= -\frac{1}{N}\sum_i\sum_{t\in M_i}\ell_{it}
                 +\beta\mathcal L_{\rm KL}.
 \label{eq:policy}
\end{align}
Here $C_{ic}$ is the panel credit $C_c$ of trajectory $i$, $r_{it}=\pi_\theta(y_{it}\mid h_{it})/\pio(y_{it}\mid h_{it})$ uses the actual token context $h_{it}$, and $\bar r_{it}=\mathrm{clip}(r_{it},0.8,1.2)$. $N$ counts trajectories with valid tokens, so each trajectory is weighted equally regardless of length; the fixed-reference KL averages tokens within each trajectory before averaging trajectories. Span credit is not multiplied by $u_a$ and leaves the scalar alignment reward unchanged.

\section{Reweighting Fails to Recover a Rare Tool-Use Action}
\label{sec:decision}
A single decision token distinguishes stopping from calling again; the plan that follows spans many tokens. If length dilution were the only problem, amplifying the action token should recover stopping. A different failure occurs before the loss is computed: for $G$ independent draws at a fixed state, an action of probability $p$ is absent with probability $(1-p)^G$. For illustration, at $p=0.03$, eight draws miss it about 78\% of the time. Reweighting cannot create a sampled stop continuation in such a group.

\begin{table}[t]
\centering\small
\begin{tabular}{@{}lrrr@{}}
\toprule
& A: GRPO & B: $5\times$ & C: DC-GRPO\\
\midrule
Train, steps 1--10 & 7.0\% & 6.9\% & 4.1\%\\
Train, steps 41--50 & 0.1\% & 0.0\% & 31.8\%\\
Validation, step 0 & 2 & 2 & 1\\
Validation, step 50 & 0 & 0 & 47\\
\bottomrule
\end{tabular}
\caption{Stopping at the second retrieval decision. Training percentages use freely sampled trajectories; validation entries count products under greedy decoding ($n=279$). Step-0 counts come from separate evaluations of the shared starting checkpoint.}
\label{tab:arms}
\end{table}

The three runs share a starting checkpoint, data, early reward and agent harness, with span credit off. A uses \grpo{}; B amplifies action advantages fivefold without changing sampling; C uses DC-GRPO with constructed groups and Equations~\ref{eq:vb}--\ref{eq:agen}. B and C share a software build; A uses an earlier build. In freely sampled training trajectories, A and B end near zero stops whereas C reaches 31.8\% in the last ten steps. In greedy validation without forced actions, C stops on 47 of 279 products at step 50, versus none for A or B. From initialization to step 50 in C, 46 products switch to stopping, none switch back, and 38 of the 46 improve on return. Their initial reference redundancy (attribute Jaccard overlap) averages 0.230 versus 0.090 across all products.

Among the 44 matched products in the attribution where C stopped and A added, the rule-based stopping term accounts for 52\% of C's return advantage over A. Over validation outputs that pass the gate, subtracting that term from logged returns shifts the C--A mean difference from $-0.0004$ to $-0.0053$. Simple amplification does not recover stopping here; arm C changes both sampling and the advantage baseline.

On all 279 products including failures, the C--A mean return difference is $+0.00434$, with a paired-product 95\% interval spanning zero (Table~\ref{tab:artifact}). C's frozen click-model score is lower than A's (0.508 vs.\ 0.538 on the 265 products scorable in all arms). B attains the highest mean return (0.072) and stops on no product. Recovering the stopping decision is a behavioural change, not a measured gain on these proxies.

\section{Choosing versus Writing under Forced Continuations}
\label{sec:condition}
\paragraph{Selection versus generation.}
Constructed groups reveal continuations under labels the policy would seldom pick freely. We call the label with the highest probed probability in $\cB$ \emph{preferred} and the remaining labels \emph{non-preferred}; both sets are forced during collection. We compare successful branched trajectories across all 50 steps of the two runs in build~1 (the $w=0.5$ comparison) (Table~\ref{tab:condition}). A favoured label has higher total reward in both runs, by 0.044 and 0.014; the gap narrows under span credit. Yet the fraction of poorly aligned panels changes from 8.79\% to 8.51\% in one run and from 6.27\% to 6.66\% in the other: no consistent label effect ($-0.28$ and $+0.39$ pp from preferred to other). The worst-panel score likewise changes by less than half a point on a 100-point scale.

\begin{table}[t]
\centering\small
\begin{tabular}{@{}lrrrr@{}}
\toprule
& \multicolumn{2}{c}{No span credit} & \multicolumn{2}{c}{Span credit 0.5}\\
\cmidrule(lr){2-3}\cmidrule(l){4-5}
& Pref. & Other & Pref. & Other\\
\midrule
Alignment error & .1455 & .1468 & .1278 & .1311\\
Low panels (\%) & 8.79 & 8.51 & 6.27 & 6.66\\
Worst panel & 76.01 & 76.32 & 78.93 & 78.52\\
Structure & .1508 & .1491 & .1650 & .1555\\
Prompt error & .0608 & .0684 & .0942 & .0874\\
Return & .1218 & .0775 & .1040 & .0899\\
Trajectories & 742 & 2,235 & 755 & 2,279\\
\bottomrule
\end{tabular}
\caption{Preferred and other forced labels in two runs from the same build. ``Low'' means a panel similarity below 75.8. Returns include terms assessing the retrieval decision; plan metrics are conditional on successful generation.}
\label{tab:condition}
\end{table}

Selection terms, including retrieval utility and stop quality, separate labels in total return, whereas writing metrics remain flat across labels. A continuation can use a supplied specification even when the policy would not choose its label: the preference lies in which candidate slot is selected, not in whether the plan can use it. This locates the effect in selection within the retrieved candidate table. Table~\ref{tab:condition} also reports higher prompt and structure errors under span credit at $w=0.5$; these arm-level shifts are separate from the label contrast.

\subsection{Nominal versus effective branch coverage}
\label{sec:branch}
Counting continuations answers whether an action was observed, not whether its observation carried weight. For branch mass $m_a=n_a u_a=\ptil_a$, we report the effective branch count
\begin{equation}
 K_{\rm eff}=\frac{(\sum_{a\in\cB}m_a)^2}{\sum_{a\in\cB}m_a^2}.
 \label{eq:ess}
\end{equation}
Since the label masses sum to one, this is $1/\sum_a\ptil_a^2$, a standard inverse-concentration statistic. We sum row weights within each label \emph{before} computing it: applying the same formula directly to rows gives $(\sum_a\ptil_a^2/n_a)^{-1}$, twice the label-level count if every label has two valid rows. Four equal label masses give four; concentrating all mass on one gives one. The span term enters without the branch weight $u_a$.

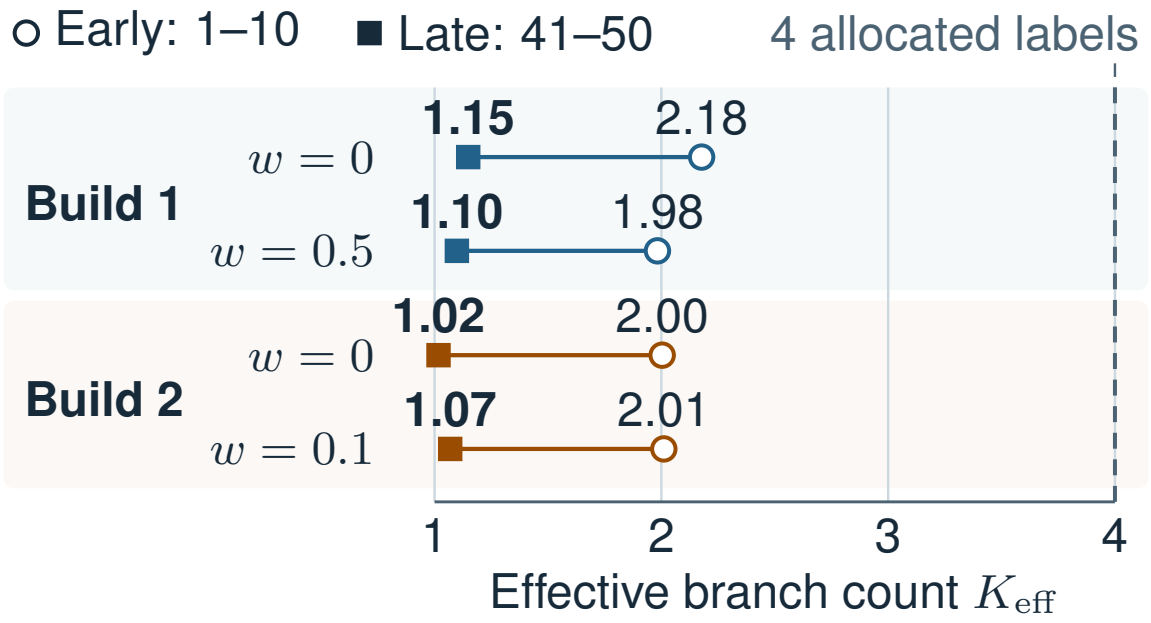
\begin{figure}[!t]
\centering
\begin{tikzpicture}[
  x=1cm,y=1cm,font=\sffamily\footnotesize,text=bhInk,
  early/.style={circle,fill=white,inner sep=0pt,minimum size=4.4pt,line width=.75pt},
  late/.style={rectangle,inner sep=0pt,minimum size=4pt,line width=.6pt},
  value/.style={anchor=south,inner sep=0pt}]
\path[fill=bhBlue!4,rounded corners=2pt] (0,1.83) rectangle (7.57,3.17);
\path[fill=bhAmber!4,rounded corners=2pt] (0,.52) rectangle (7.57,1.76);
\node[anchor=west,inner sep=0pt] at (.13,2.41) {\textbf{Build 1}};
\node[anchor=west,inner sep=0pt] at (.13,1.11) {\textbf{Build 2}};

\def\axisleft{2.85}
\def\unitwidth{1.50}
\pgfmathsetmacro{\axisright}{\axisleft+3*\unitwidth}
\foreach \tick in {1,2,3,4} {
  \pgfmathsetmacro{\tickx}{\axisleft+\unitwidth*(\tick-1)}
  \draw[bhRule,line width=.45pt] (\tickx,.43)--(\tickx,3.17);
  \node[anchor=north,inner sep=0pt] at (\tickx,.33) {\tick};
}
\draw[bhSlate,line width=.55pt] (\axisleft,.43)--(\axisright,.43);
\draw[bhSlate,densely dashed,line width=.75pt] (\axisright,.43)--(\axisright,3.24);
\node[anchor=north,inner sep=0pt] at ({(\axisleft+\axisright)/2},-.03) {Effective branch count $K_{\rm eff}$};

\foreach \rowy/\weight/\earlymean/\latemean/\runink in {
  2.71/0/2.17750/1.14828/bhBlue,
  2.09/0.5/1.98274/1.09833/bhBlue,
  1.40/0/2.00359/1.01736/bhAmber,
  .78/0.1/2.01084/1.06886/bhAmber} {
  \pgfmathsetmacro{\earlypos}{\axisleft+\unitwidth*(\earlymean-1)}
  \pgfmathsetmacro{\latepos}{\axisleft+\unitwidth*(\latemean-1)}
  \node[anchor=east,inner sep=0pt] at (2.46,\rowy) {$w=\weight$};
  \draw[draw=\runink,line width=.8pt] (\latepos,\rowy)--(\earlypos,\rowy);
  \node[early,draw=\runink] at (\earlypos,\rowy) {};
  \node[late,draw=\runink,fill=\runink] at (\latepos,\rowy) {};
  \node[value] at (\earlypos,{\rowy+.14}) {\pgfmathprintnumber[verbatim,fixed,fixed zerofill,precision=2]{\earlymean}};
  \node[value] at (\latepos,{\rowy+.14}) {\textbf{\pgfmathprintnumber[verbatim,fixed,fixed zerofill,precision=2]{\latemean}}};
}

\node[early,draw=bhInk] at (.15,3.53) {};
\node[anchor=west,inner sep=0pt] at (.33,3.53) {Early: 1--10};
\node[late,draw=bhInk,fill=bhInk] at (2.42,3.53) {};
\node[anchor=west,inner sep=0pt] at (2.60,3.53) {Late: 41--50};
\node[anchor=east,text=bhSlate,inner sep=0pt] at (7.52,3.53) {4 allocated labels};
\draw[bhSlate,line width=.45pt] (\axisright,3.33)--(\axisright,3.24);
\end{tikzpicture}
\caption{\textbf{Four sampled labels; late $K_{\rm eff}$ is 1.02--1.15.} Each row pairs the two window means for one original layout run (steps 1--10 and 41--50). $w$ is the span-credit weight. The dashed line marks the four allocated labels. $K_{\rm eff}$ measures base-weight concentration. Group counts: Table~\ref{tab:ess}.}
\label{fig:branch-weights}
\end{figure}

In the four original layout runs, we group 12,430 logged branch rows by run, training step and rollout group ID, obtaining 1,555 groups. Four action labels are recorded in every group, including after removing logged service drops. Figure~\ref{fig:branch-weights} shows that the mean $K_{\rm eff}$ falls in all four runs: from 1.98--2.18 in steps 1--10 to 1.02--1.15 in steps 41--50. In the late window the four sampled labels retain at least 99.7\% of the probe mass on average in each run. The low effective counts therefore reflect imbalance \emph{within} the sampled set while the sampled set covers virtually all probe mass.

Late exact-zero rates range from 0.7\% to 32.1\% of branch labels (Table~\ref{tab:ess}). Even the control with only 0.7\% exact zeros has an effective count of 1.15, showing that a nonzero coefficient can still carry little mass.

\paragraph{Cross-task check: text-only retrieval.}
The same gap appears without a renderer or a learned judge. We adapt HotpotQA's distractor setting \citep{yang2018hotpotqa}: after seeing one passage, the agent either stops or retrieves one of three more before answering. Four LoRA runs use answer F1 as the sole reward. We compare steps 5 and 10 with steps 45 and 50 on the same 128 held-out questions, forcing two answers per action. Mean $K_{\rm eff}$ falls from 1.816 to 1.373 (24.4\%), with a decline of 0.429--0.464 in every seed (Table~\ref{tab:hotpotqa}); all four paired-question intervals exclude zero. The four legal labels account for at least 99.8\% of full-vocabulary probability on average at every checkpoint. Concentration is not limited to the shift from stopping to retrieving: renormalizing over the three \textsc{add} actions still gives a decline in every run, averaging 1.701 to 1.426.

Equal-action answer F1 remains stable (0.521 to 0.524), while offline F1 under each checkpoint's action distribution rises from 0.581 to 0.632. Decomposing this change on the forced answers attributes it primarily to action reweighting rather than changes in answer scores within actions (Appendix~\ref{app:hotpotqa}). Constrained greedy stopping falls from 59\% at initialization to 19--20\% at step 50, the same shift away from the initially preferred stop action that accompanies weight concentration in the layout task. Weight concentration therefore coexists with stable per-action answer quality.

\section{Span Credit: Alignment and Retrieval Behaviour}
\label{sec:span}
For span credit, the intervention is the added term in Equation~\ref{eq:cell}; the scalar alignment reward is unchanged. We calibrated the judge before training using 4,869 panels. Across three repeated judgments on each of 360 panels, scores did not vary in this calibration sample. Panel-type offsets were modest relative to within-panel-type variation; a global baseline and gate $g=1.5$ retained about a tenth of panels. The gate focuses credit on unusually good or poor descriptions rather than changing all nine advantages on every trajectory.

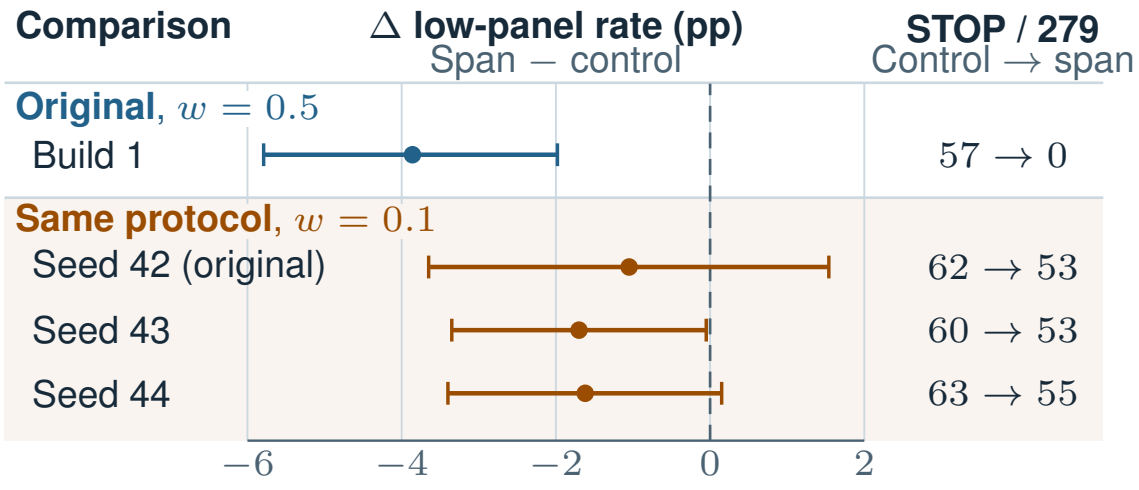
\begin{figure}[t]
\centering
\begin{tikzpicture}[x=.51cm,y=.58cm,font=\sffamily\scriptsize,text=bhInk,
  every node/.style={inner sep=0pt,outer sep=0pt}]
\fill[bhAmber!6] (0,.48) rectangle (14.25,3.25);
\node[anchor=west,font=\sffamily\scriptsize\bfseries] at (.14,5.18) {Comparison};
\node[font=\sffamily\scriptsize\bfseries] at (7.15,5.18) {$\Delta$ low-panel rate (pp)};
\node[text=bhSlate] at (7.15,4.80) {Span $-$ control};
\node[font=\sffamily\scriptsize\bfseries] at (12.95,5.18) {STOP / 279};
\node[text=bhSlate] at (12.95,4.80) {Control $\to$ span};
\draw[bhRule,line width=.5pt] (0,4.56)--(14.25,4.56);
\draw[bhRule,line width=.5pt] (0,3.25)--(14.25,3.25);
\foreach \tick in {-6,-4,-2,0,2}{
  \draw[bhRule,line width=.35pt] ({9.15+\tick},.48)--({9.15+\tick},4.55);
  \node[text=bhSlate,anchor=north] at ({9.15+\tick},.36) {$\tick$};
}
\draw[bhSlate,densely dashed,line width=.5pt] (9.15,.48)--(9.15,4.55);
\draw[bhSlate,line width=.45pt] (3.15,.48)--(11.15,.48);
\node[anchor=west,fill=white,text=bhBlue] at (.14,4.26) {\textbf{Original}, $w=0.5$};
\node[anchor=west] at (.36,3.74) {Build 1};
\node[anchor=west,fill=bhAmber!6,text=bhAmber] at (.14,2.98) {\textbf{Same protocol}, $w=0.1$};
\node[anchor=west] at (.36,2.46) {Seed 42 (original)};
\node[anchor=west] at (.36,1.74) {Seed 43};
\node[anchor=west] at (.36,1.02) {Seed 44};
\foreach \runink/\rowy/\effect/\lowbound/\highbound/\controlstops/\spanstops in {
  bhBlue/3.74/-3.86/-5.79/-1.98/57/0,
  bhAmber/2.46/-1.05/-3.65/1.54/62/53,
  bhAmber/1.74/-1.70/-3.35/-.05/60/53,
  bhAmber/1.02/-1.62/-3.40/.15/63/55}{
  \pgfmathsetmacro{\leftci}{9.15+(\lowbound)}
  \pgfmathsetmacro{\rightci}{9.15+(\highbound)}
  \pgfmathsetmacro{\estimate}{9.15+(\effect)}
  \draw[\runink,line width=.85pt] (\leftci,\rowy)--(\rightci,\rowy);
  \draw[\runink,line width=.65pt] (\leftci,{\rowy-.13})--(\leftci,{\rowy+.13});
  \draw[\runink,line width=.65pt] (\rightci,{\rowy-.13})--(\rightci,{\rowy+.13});
  \fill[\runink] (\estimate,\rowy) circle (1.65pt);
  \node at (12.95,\rowy) {$\controlstops\to\spanstops$};
}
\end{tikzpicture}
\caption{\textbf{Low-panel rate and stopping at step 50.} Negative differences mean fewer low-scoring panels among jointly scorable products. Bars are 95\% within-run paired-product intervals. The equal-seed mean at $w=0.1$ is $-1.46$ pp; seed~42 is the original build~2 comparison. The right column counts greedy \textsc{stop} decisions per arm. See Table~\ref{tab:validation} for denominators.}
\label{fig:tradeoff}
\end{figure}

\paragraph{Lower-weight results across seeds.}
At step 50, we compare each $w=0.1$ policy with its seed-matched zero-weight control. On jointly scorable grids, regardless of the second action, the training judge's low-panel rate (scores below 75.8) fell by 1.05, 1.70, and 1.62 percentage points at seeds 42, 43, and 44 (mean: 1.46 points). Two of the three within-run 95\% paired intervals include zero (Figure~\ref{fig:tradeoff}); the equal-seed mean difference remains negative under extreme assignments for uncounted panels (Appendix~\ref{app:validation}). On all 279 validation products per arm, the credited policies stopped on 53--55 products, versus 60--63 for their controls (7--9 fewer per pair). Section~\ref{sec:eval} evaluates blinded preference between rendered grids.

\paragraph{Why test a lower weight?}
In the original build~1 comparison, the $w=0.5$ policy did not stop on any validation product, versus 57 stops for its control. The low-panel rate fell by 3.86 points on 236 jointly scorable products (95\% paired-product confidence interval, CI, for span minus control: $[-5.79,-1.98]$ pp). The intervention adds advantages only to planning tokens without directly rescaling the action coefficient (Equation~\ref{eq:cell}). In an offline reconstruction, the sum of absolute span coefficients was large relative to the absolute second-action coefficient. This motivated the original $w=0.1$ comparison in build~2 (seed~42), which we repeated at seeds 43 and 44. The two weights were tested in different builds, so these results do not establish a dose--response relationship.

\begin{table}[t]
\centering\small
\begin{tabular}{@{}lrrr@{}}
\toprule
& $0.5-0$ & $0.1-0$ & Control gap\\
\midrule
Panel penalty (raw) & $-.0185$ & $-.0114$ & .00001\\
Alignment & $+.0057$ & $+.0036$ & .00039\\
Engagement & $+.0010$ & $-.0020$ & .00127\\
Prompt spec. & $-.00173$ & $-.00151$ & .00137\\
Stop term & $-.00903$ & $+.00113$ & ---\\
Total reward & $-.0068$ & $-.0005$ & .0036\\
Reference usage & $-1.036$ & $-.220$ & .030\\
\bottomrule
\end{tabular}
\caption{Original within-build contrasts over nonfailed training and validation rollouts; the $w=0.1$ comparison uses seed~42. The last column is the absolute gap between the original zero-weight runs. A smaller raw panel penalty and a larger weighted alignment contribution indicate better measured alignment. Units vary by row.}
\label{tab:span}
\end{table}

\paragraph{Checks on the original comparisons.}
Panel-derived metrics over nonfailed rollouts favour span credit in both original comparisons (Table~\ref{tab:span}). When both policies requested a second reference, the low-panel differences were $-2.75$ points (CI $[-4.72,-0.78]$) at $w=0.5$ and $-2.04$ points (CI $[-4.72,+0.58]$) at $w=0.1$ (seed~42 only). Table~\ref{tab:validation} reports the denominators and failure counts.

\section{Auditing Credit across Judges and Questions}
\label{sec:eval}
The panel judge compares each description with its rendered panel. A lower fraction of low-scoring panels and a higher minimum score summarize the \emph{same nine observations}. The automated audits use the original four layout runs; the blinded comparison at $w=0.1$ covers all three seeds. Changing judges retains the plan--panel question, while other instruments assess the finished artifact (Table~\ref{tab:layers}).

\paragraph{Measure shared signal before counting metrics.}
For each logged reward component $c$, let $v_c$ be its values on nonfailed trajectories. From backend metadata, identify the two active components derived from the panel judge, $\cT$: alignment error and the panel penalty. We compute
\begin{equation}
 \rho_c=\max_{t\in\cT,\,t\ne c}
 \left|\mathrm{Spearman}(v_c,v_t)\right|.
 \label{eq:rho}
\end{equation}
Across the four runs, the two panel-derived components correlate at 0.614. Every measured outside component scores below 0.08; the highest is retrieval cost (0.077), followed by the engagement predictor (0.055). The two panel-derived metrics therefore form one metric family; the remaining components do not share the panel judge's score source and correlate weakly with the panel metrics ($|\rho|<0.08$).

\begin{table*}[t]
\centering\small
\begin{tabularx}{\textwidth}{@{}p{.21\textwidth}p{.28\textwidth}X@{}}
\toprule
Instrument & Question asked & What the comparison shows\\
\midrule
Training-family judge & Does the rendered panel match its description? & Panel-derived measures improve in both matched blocks. Their shared score source is known.\\
Different judge family & Does the panel match its description under a different judge? & On the same scored products, the GPT-family judge's worst-panel contrast is $+3.75$ points at $w=0.5$ and $+1.64$ at $w=0.1$.\\
Engagement predictor & Which artifact has higher predicted engagement? & The sign reverses across blocks; historical within-product ranking accuracy is 0.54.\\
Blinded preference & Which of two rendered outputs is preferred? & Mean non-tie preference for credit: 66.5\% across three seeds at $w=0.1$; 71.3\% in the separate $w=0.5$ comparison.\\
\bottomrule
\end{tabularx}
\caption{Span-credit evidence organized by the question each instrument asks. The automated comparisons use the original four runs (seed~42 at $w=0.1$); blinded preference covers all three seeds at $w=0.1$.}
\label{tab:layers}
\end{table*}

\paragraph{Different judge, same construct.}
We rescore outputs with a GPT-family judge that, like the training judge, first describes each panel without seeing the plan, then compares those observations with the requested fields. A negative control rotates the planned descriptions while preserving the subject matter (Appendix~\ref{app:judge}). Within each build, we match products for which both policies added a reference and both judges scored all nine panels. This gives 182 paired products at $w=0.5$ and 211 at $w=0.1$.

On those same outputs, the GPT-family judge's worst-panel score rises by 3.75 and 1.64 points, respectively, compared with 3.84 and 1.83 under the training judge (Table~\ref{tab:rescore}). Under the GPT-family judge, the share of panels at or below the historical 70.9 cutoff falls by 1.53 and 1.37 percentage points. At the earlier tenth-percentile cutoff (83.0), the differences are $-2.93$ and $-0.79$ points; the $w=0.5$ interval excludes zero and the $w=0.1$ interval includes it (Appendix~\ref{app:judge}). The training-judge result of $-3.86$ points in Section~\ref{sec:span} uses a larger paired set and a cutoff of 75.8. The worst-panel contrast thus holds under a different judge family on the same double-\textsc{add} pairs.

\paragraph{Different construct: predicted engagement.}
The engagement model does not use the panel judge's scores. Its weighted contribution changes by $+0.0010$ and $-0.0020$ in the two blocks, and its within-product pair-ranking accuracy on historical engagement is 0.54 (chance 0.50; estimated ceiling 0.762). The sign reverses across blocks and the magnitude is small relative to the cross-build control gap (0.00127); predicted engagement does not track the training effect.

\paragraph{Different construct: blinded choice.}
At $w=0.1$, the blind comparison used 180 products with step-50 renderings from both the credited policy and its seed-matched control at all three seeds; it does not require both policies to add a reference. Rotating product sets across reviewers and seeds gave one judgment for each of the 540 product--seed pairs. The credited grids won more often than they lost for every reviewer in every seed. With equal reviewer weights, preference for credit was 66.5\% among non-ties and 61.1\% with ties counted as half a win (Table~\ref{tab:blind-low}).

In the original $w=0.5$ comparison, three reviewers assessed the same 180 pairs for which both policies added a second reference and rendered a valid grid. Mean non-tie preference for credit was 71.3\%; the original review met its pre-specified rule with 72.1\% among non-ties ($p<10^{-4}$; Appendix~\ref{app:blind}).

\paragraph{Why human preference and total return can differ.}
At $w=0.5$, mean return over nonfailed rollouts is 0.0068 below the control, about twice the 0.0036 gap between the two zero-weight runs; we therefore treat the return difference as descriptive. The largest component difference is the stop-decision term ($-0.0090$), which evaluates a decision the reviewer does not see; removing it from logged totals leaves a difference of $+0.0023$. The stop-term contrast is positive in build~2 ($w=0.1$), so this attribution is specific to the $w=0.5$ comparison. Human preference and total return can diverge because reviewers judge the rendered artifact, while the stop term scores whether a retrieval was necessary.

\section{How to Audit a Credit Claim}
\label{sec:protocols}
Our experiments yield a short audit protocol that applies to other agentic training loops.

\paragraph{Measure objective weight alongside coverage.}
For a tool-use decision, log natural action counts and the weights of forced alternatives; report sampled and effective branch counts separately. For text planning after a tool observation, state the candidate set and report action-dependent reward terms separately from generation metrics. For a local span, retain its text offsets, score source, and the final artifact: an artifact--plan agreement score cannot by itself identify whether a mismatch arose in writing or rendering.

\paragraph{Match the design before attributing a gain.}
Record software and judge versions with each trajectory, and match runs within a build. When auditing a change between checkpoints, reuse the same held-out inputs and action set, and report the shift by seed rather than pooling repeated evaluations. When comparing judges, match the artifacts they score and report each cutoff. Report item-level intervals for a fixed policy, and treat the training run as the unit for any claim about the training procedure. The original two zero-credit controls differ by $0.0036$ in return, whereas a test treating their trajectories as independent gives $t=2.35$. Thousands of trajectories describe two policies; they are not two thousand training runs. Our product-level intervals are fixed-policy comparisons and do not estimate run-to-run variance.

\paragraph{Choose the next evaluator by the remaining question.}
Trace each metric to its inputs, and compute associations on pairwise complete, nonfailed rows. A judge swap tests robustness to model choice; blinded artifact preference tests a different construct. Fix the primary question, tie treatment, and invalidation rules before seeing votes, and report instrument resolution alongside the effect. Branch-weight and provenance diagnostics reuse existing logs; human comparisons and cross-family rescoring require additional cost.

\section{Conclusion}
\label{sec:conclusion}
Forcing an action into a rollout group makes its continuation observable, but does not by itself give it appreciable weight in the objective. We observe this gap in layout planning and across all four seeds of a text-only retrieval task, where weight concentration coexists with stable per-action answer quality. Forced continuations further show that the policy's preference lies in selection rather than in how a plan is written. In layout planning, credit assigned only to planning text also changes retrieval. At $w=0.1$, the policies retain stopping on 53--55 of 279 products and lower the low-panel rate in all three seed-matched comparisons (mean reduction: 1.46 points). Blinded reviewers favour the credited grids in each seed. At $w=0.5$, alignment improves under both judges while the stopping count moves from 57 to zero. An audit of agentic reinforcement learning should therefore report which actions are sampled, how the objective weights them, and what the resulting text achieves under independent evaluators.

\section*{Limitations}
\label{sec:limitations}
Our experiments use one 9B model family, 50-step runs, and one retrieval tool; the text-only check uses a fixed candidate set, and the layout pipeline is an internal product pipeline rather than a public benchmark. The $w=0.5$ and $w=0.1$ layout results come from different builds, so we report them as separate comparisons rather than a dose--response relationship. Alignment is scored by judges comparing a plan with its rendering, so scores also reflect the fixed renderer's realization; judge families use different scales, and we compare within-judge cutoffs. The blind assessments measure offline preference between paired renderings. Code and data for the original layout comparisons are included in the supplementary materials.

\section*{Ethics Statement}
The task produces commercial product layouts evaluated offline. The blind assessments used internal reviewers who received task instructions without seeing system identities. The engagement model was trained on aggregate historical interactions and used only for offline scoring; no individual user data are reported.

\bibliography{references}

@article{shao2024deepseekmath,
  title={DeepSeekMath: Pushing the Limits of Mathematical Reasoning in Open Language Models},
  author={Shao, Zhihong and Wang, Peiyi and Zhu, Qihao and Xu, Runxin and Song, Junxiao and
          Bi, Xiao and Zhang, Haowei and Zhang, Mingchuan and Li, Y.~K. and Wu, Y. and Guo, Daya},
  journal={arXiv preprint arXiv:2402.03300},
  year={2024}
}

@inproceedings{hou2025treerl,
  title={{TreeRL}: {LLM} Reinforcement Learning with On-Policy Tree Search},
  author={Hou, Zhenyu and Hu, Ziniu and Li, Yujiang and Lu, Rui and Tang, Jie and Dong, Yuxiao},
  booktitle={Proceedings of the 63rd Annual Meeting of the Association for Computational Linguistics (Volume 1: Long Papers)},
  year={2025}, doi={10.18653/v1/2025.acl-long.604}
}

@inproceedings{ji2026tree,
  title={Tree Search for {LLM} Agent Reinforcement Learning},
  author={Ji, Yuxiang and Ma, Ziyu and Wang, Yong and Chen, Guanhua and Chu, Xiangxiang and Wu, Liaoni},
  booktitle={International Conference on Learning Representations},
  year={2026}, url={https://arxiv.org/abs/2509.21240}
}

@inproceedings{xiao2023evaluation,
  title={Evaluating Evaluation Metrics: A Framework for Analyzing {NLG} Evaluation Metrics using Measurement Theory},
  author={Xiao, Ziang and Zhang, Susu and Lai, Vivian and Liao, Q. Vera},
  booktitle={Proceedings of the 2023 Conference on Empirical Methods in Natural Language Processing},
  pages={10967--10982}, year={2023}, doi={10.18653/v1/2023.emnlp-main.676}
}

@article{dong2025arpo,
  title={Agentic Reinforced Policy Optimization},
  author={Dong, Guanting and Mao, Hangyu and Ma, Kai and Bao, Licheng and Chen, Yifei and others},
  journal={arXiv preprint arXiv:2507.19849},
  year={2025}
}

@inproceedings{yang2018hotpotqa,
  title={{HotpotQA}: A Dataset for Diverse, Explainable Multi-hop Question Answering},
  author={Yang, Zhilin and Qi, Peng and Zhang, Saizheng and Bengio, Yoshua and
          Cohen, William and Salakhutdinov, Ruslan and Manning, Christopher D.},
  booktitle={Proceedings of the 2018 Conference on Empirical Methods in Natural Language Processing},
  pages={2369--2380},
  year={2018}, doi={10.18653/v1/D18-1259}
}

@inproceedings{liu2026effectiveness,
  title={On Effectiveness and Efficiency of Agentic Tool-calling and {RL} Training},
  author={Liu, Tong and Qian, Cheng and Cief, Matej and He, Yuan and Dan, Daniele and Aletras, Nikolaos and Kazai, Gabriella},
  booktitle={Proceedings of the 43rd International Conference on Machine Learning},
  series={Proceedings of Machine Learning Research},
  volume={306}, pages={77995--78008}, publisher={PMLR},
  year={2026}, url={https://proceedings.mlr.press/v306/liu26de.html}
}

@inproceedings{guo2025spo,
  title={Segment Policy Optimization: Effective Segment-Level Credit Assignment in {RL} for Large Language Models},
  author={Guo, Yiran and Xu, Lijie and Liu, Jie and Ye, Dan and Qiu, Shuang},
  booktitle={Advances in Neural Information Processing Systems},
  year={2025}, url={https://arxiv.org/abs/2505.23564}
}

@article{wu2023fine,
  title={Fine-Grained Human Feedback Gives Better Rewards for Language Model Training},
  author={Wu, Zeqiu and Hu, Yushi and Shi, Weijia and Dziri, Nouha and Suhr, Alane and Ammanabrolu, Prithviraj and Smith, Noah A. and Ostendorf, Mari and Hajishirzi, Hannaneh},
  journal={Advances in Neural Information Processing Systems},
  year={2023}, url={https://arxiv.org/abs/2306.01693}
}

@inproceedings{lightman2023lets,
  title={Let's Verify Step by Step},
  author={Lightman, Hunter and Kosaraju, Vineet and Burda, Yura and Edwards, Harrison and
          Baker, Bowen and Lee, Teddy and Leike, Jan and Schulman, John and Sutskever, Ilya and
          Cobbe, Karl},
  booktitle={International Conference on Learning Representations (ICLR)},
  year={2024}
}

@article{uesato2022solving,
  title={Solving Math Word Problems with Process- and Outcome-Based Feedback},
  author={Uesato, Jonathan and Kushman, Nate and Kumar, Ramana and Song, Francis and
          Siegel, Noah and Wang, Lisa and Creswell, Antonia and Irving, Geoffrey and
          Higgins, Irina},
  journal={arXiv preprint arXiv:2211.14275},
  year={2022}
}

@inproceedings{gao2023scaling,
  title={Scaling Laws for Reward Model Overoptimization},
  author={Gao, Leo and Schulman, John and Hilton, Jacob},
  booktitle={International Conference on Machine Learning (ICML)},
  year={2023}
}

@inproceedings{zheng2023judging,
  title={Judging LLM-as-a-Judge with MT-Bench and Chatbot Arena},
  author={Zheng, Lianmin and Chiang, Wei-Lin and Sheng, Ying and Zhuang, Siyuan and Wu, Zhanghao
          and Zhuang, Yonghao and Lin, Zi and Li, Zhuohan and Li, Dacheng and Xing, Eric and
          Zhang, Hao and Gonzalez, Joseph E. and Stoica, Ion},
  booktitle={Advances in Neural Information Processing Systems (NeurIPS)},
  year={2023}
}

@article{panickssery2024llm,
  title={LLM Evaluators Recognize and Favor Their Own Generations},
  author={Panickssery, Arjun and Bowman, Samuel R. and Feng, Shi},
  journal={arXiv preprint arXiv:2404.13076},
  year={2024}
}

@inproceedings{henderson2018deep,
  title={Deep Reinforcement Learning That Matters},
  author={Henderson, Peter and Islam, Riashat and Bachman, Philip and Pineau, Joelle and
          Precup, Doina and Meger, David},
  booktitle={AAAI Conference on Artificial Intelligence},
  year={2018}
}

@inproceedings{agarwal2021deep,
  title={Deep Reinforcement Learning at the Edge of the Statistical Precipice},
  author={Agarwal, Rishabh and Schwarzer, Max and Castro, Pablo Samuel and
          Courville, Aaron and Bellemare, Marc G.},
  booktitle={Advances in Neural Information Processing Systems (NeurIPS)},
  year={2021}
}

@inproceedings{mei2020global,
  title={On the Global Convergence Rates of Softmax Policy Gradient Methods},
  author={Mei, Jincheng and Xiao, Chenjun and Szepesv{\'a}ri, Csaba and Schuurmans, Dale},
  booktitle={International Conference on Machine Learning (ICML)},
  year={2020}
}

@inproceedings{sheng2025hybridflow,
  title={{HybridFlow}: A Flexible and Efficient {RLHF} Framework},
  author={Sheng, Guangming and Zhang, Chi and Ye, Zilingfeng and Wu, Xibin and Zhang, Wang
          and Zhang, Ru and Peng, Yanghua and Lin, Haibin and Wu, Chuan},
  booktitle={Proceedings of the Twentieth European Conference on Computer Systems (EuroSys)},
  pages={1279--1297}, year={2025}, doi={10.1145/3689031.3696075}
}

@inproceedings{jin2025searchr1,
  title={{Search-R1}: Training {LLMs} to Reason and Leverage Search Engines with Reinforcement Learning},
  author={Jin, Bowen and Zeng, Hansi and Yue, Zhenrui and Yoon, Jinsung and Arik, Sercan O. and Wang, Dong and Zamani, Hamed and Han, Jiawei},
  booktitle={Second Conference on Language Modeling (COLM)},
  year={2025}, url={https://openreview.net/forum?id=Rwhi91ideu}
}

@inproceedings{sun2026autosearch,
  title={{AutoSearch}: Adaptive Search Depth for Efficient Agentic {RAG} via Reinforcement Learning},
  author={Sun, Jingbo and Chong, Wenyue and Tu, Songjun and Zhang, Qichao and Zhang, Yaocheng
          and Chai, Jiajun and Wang, Xiaohan and Lin, Wei and Yin, Guojun and Zhao, Dongbin},
  booktitle={Findings of the Association for Computational Linguistics: ACL 2026},
  pages={28059--28079}, year={2026}, doi={10.18653/v1/2026.findings-acl.1399}
}

@inproceedings{feng2025gigpo,
  title={Group-in-Group Policy Optimization for {LLM} Agent Training},
  author={Feng, Lang and Xue, Zhenghai and Liu, Tingcong and An, Bo},
  booktitle={Advances in Neural Information Processing Systems},
  volume={38}, year={2025}, doi={10.52202/085713-1544}
}

@inproceedings{zhang2026treepsrag,
  title={{TreePS-RAG}: Tree-based Process Supervision for Reinforcement Learning in Agentic {RAG}},
  author={Zhang, Tianhua and Li, Kun and Li, Junan and Li, Yunxiang and Luo, Hongyin and Wu, Xixin and Glass, James R. and Meng, Helen M.},
  booktitle={Findings of the Association for Computational Linguistics: EMNLP 2026},
  pages={21297--21316}, year={2026}, doi={10.18653/2026.findings-emnlp.1007}
}

@inproceedings{hao2023promptist,
  title={Optimizing Prompts for Text-to-Image Generation},
  author={Hao, Yaru and Chi, Zewen and Dong, Li and Wei, Furu},
  booktitle={Advances in Neural Information Processing Systems},
  volume={36}, year={2023}, doi={10.52202/075280-2923}
}

@inproceedings{ye2026strupo,
  title={From Structural Feedback to Prompt Policies: Learning Faithful Text-to-Image Prompt Editors},
  author={Ye, Wentao and Ye, Yali and Xiao, Zhiqing and Peng, Ru and Ti, Xinpeng and Li, Liyao and Shen, Zhanming and Lu, Peng and Zhang, Jie and Wang, Haobo},
  booktitle={Conference on Neural Information Processing Systems (NeurIPS)},
  year={2026}, url={https://neurips.cc/virtual/2026/poster/154418}
}

@inproceedings{liang2024richhf,
  title={Rich Human Feedback for Text-to-Image Generation},
  author={Liang, Youwei and He, Junfeng and Li, Gang and Li, Peizhao and Klimovskiy, Arseniy and
          Carolan, Nicholas and Sun, Jiao and Pont-Tuset, Jordi and Young, Sarah and Yang, Feng and
          Ke, Junjie and Dvijotham, Krishnamurthy Dj and Collins, Katherine M. and Luo, Yiwen and
          Li, Yang and Kohlhoff, Kai J. and Ramachandran, Deepak and Navalpakkam, Vidhya},
  booktitle={Proceedings of the IEEE/CVF Conference on Computer Vision and Pattern Recognition},
  pages={19401--19411}, year={2024}, url={https://openaccess.thecvf.com/content/CVPR2024/html/Liang_Rich_Human_Feedback_for_Text-to-Image_Generation_CVPR_2024_paper.html}
}

@article{schulman2017ppo,
  title={Proximal Policy Optimization Algorithms},
  author={Schulman, John and Wolski, Filip and Dhariwal, Prafulla and Radford, Alec and Klimov, Oleg},
  journal={arXiv preprint arXiv:1707.06347},
  year={2017}, url={https://arxiv.org/abs/1707.06347}
}

@inproceedings{ciosek2018expected,
  title={Expected Policy Gradients},
  author={Ciosek, Kamil and Whiteson, Shimon},
  booktitle={Proceedings of the Thirty-Second AAAI Conference on Artificial Intelligence (AAAI)},
  pages={2868--2875},
  year={2018}
}
\appendix
\section{Estimator and Run Details}
\label{app:estimator}
\label{app:repro}
The parser maps an \textsc{add} label to a candidate reference identifier, or accepts \textsc{stop} on the second turn. Tool observations enter the context but are masked from the policy loss. In independent groups, normalized returns are distributed over valid output tokens; in constructed groups the first retrieval receives no base selection credit. We pool returns by product and second-decision label, not by stable reference identifier. The reference distribution is approximated with short action-prefix token probes in the coordinator's context. Positive mass is renormalized over valid labels. A zero total on an otherwise valid set falls back to uniform weights; an unusable branching session falls back to independent sampling.

We use veRL \citep{sheng2025hybridflow}. Equation~\ref{eq:policy} uses the current-to-old token probability ratio, not the label probe. Its fixed-reference KL regularizer is separate from the scalar environment return. Downstream services do not receive policy gradients. The shared agent harness checks legal actions, masks tool observations, applies turn-specific budgets, retries failed generation, and filters service failures. The four original span-study runs used eight GPUs, AdamW with learning rate $10^{-6}$, one PPO epoch per batch, symmetric clipping at 0.2, a KL coefficient of 0.005, zero entropy bonus, and rollout temperature 1.0. All completed 50 actor updates and used greedy decoding at step 50 on the same 279 validation products. A further unbranched run under the later reward configuration produced no stops on the 279 validation products at step 50; it uses another build.

\paragraph{Span routing.}
Map description character intervals to the effective planning segment, clip at truncation, and avoid assigning a shared boundary token twice. If the decoded text cannot be aligned reliably, retain base credit only. The global moving mean and scale start at 91.5 and 8.0 on the judge's 0--100 scale. After the batch, update them with its valid panel scores (decay 0.99); the lower bound for the batch standard deviation in this update is $10^{-3}$. A panel's credit is shared across its surviving tokens, so extending its description does not multiply its total local credit.

\paragraph{Branch-weight audit.}
Group raw branch rows by run, step and rollout group ID, not trajectory slot. Check that the probe and allocation agree across rows. Removing logged service drops leaves all four labels represented.

\begin{table}[t]
\centering\small
\begin{tabular}{@{}crrrrrr@{}}
\toprule
Build & $w$ & \multicolumn{2}{c}{Early} & \multicolumn{3}{c}{Late}\\
\cmidrule(lr){3-4}\cmidrule(l){5-7}
 & & $n$ & $K_{\rm eff}$ & $n$ & $K_{\rm eff}$ & Zero \%\\
\midrule
1 & 0   & 69 & 2.18 & 74 & 1.15 & 0.7\\
1 & 0.5 & 73 & 1.98 & 77 & 1.10 & 32.1\\
2 & 0   & 87 & 2.00 & 82 & 1.02 & 26.8\\
2 & 0.1 & 72 & 2.01 & 77 & 1.07 & 27.3\\
\bottomrule
\end{tabular}
\caption{Values behind Figure~\ref{fig:branch-weights}. Early and late are steps 1--10 and 41--50 respectively; $n$ counts distinct rollout groups. The last column is the fraction of allocated labels with zero recorded base weight in the late window.}
\label{tab:ess}
\end{table}

\section{Matched Validation and Credit Scale}
\label{app:validation}
The four original runs used branching and the same named reward configuration. Historical build labels track timestamps of selected runtime files. The 0.0036 return gap between their zero-weight controls combines build and run differences. To motivate the lower-weight run, we reconstructed the second-action advantage and the sum of absolute added span advantages per branched trajectory from logged returns, branch weights and panel annotations. Moving statistics were approximated offline. Seed~42 is the original build~2 pair; seeds 43 and 44 repeat its $w=0$ versus $w=0.1$ protocol on the same 279 validation products.

\begin{table*}[t]
\centering\small
\begin{tabular}{@{}lrrrr@{}}
\toprule
Comparison & Scorable grids & Failures (service) & \textsc{stop} & Marginal low / scored \\
\midrule
$w=0.5$, build 1 & 254 / 259 & 25 (21) / 20 (18) & 57 / 0 & 191/2286 vs.\ 98/2331 \\
$w=0.1$, seed 42 & 274 / 277 & 5 (1) / 2 (0) & 62 / 53 & 212/2466 vs.\ 187/2493 \\
$w=0.1$, seed 43 & 276 / 277 & 3 (2) / 2 (0) & 60 / 53 & --- \\
$w=0.1$, seed 44 & 275 / 276 & 4 (1) / 3 (0) & 63 / 55 & --- \\
\bottomrule
\end{tabular}
\par\medskip
\setlength{\tabcolsep}{5pt}
\begin{tabular}{@{}llrrrr@{}}
\toprule
Comparison & Paired subset & Products & Control low / scored & Span low / scored & $\Delta$ pp [95\% CI] \\
\midrule
$w=0.5$, build 1 & Both scorable & 236 & 173 / 2124 & 91 / 2124 & $-3.86$ [$-5.79$, $-1.98$] \\
$w=0.5$, build 1 & Both scorable and \textsc{add} & 186 & 117 / 1674 & 71 / 1674 & $-2.75$ [$-4.72$, $-0.78$] \\
$w=0.1$, seed 42 & Both scorable & 274 & 212 / 2466 & 186 / 2466 & $-1.05$ [$-3.65$, $+1.54$] \\
$w=0.1$, seed 42 & Both scorable and \textsc{add} & 212 & 156 / 1908 & 117 / 1908 & $-2.04$ [$-4.72$, $+0.58$] \\
$w=0.1$, seed 43 & Both scorable & 275 & 210 / 2475 & 168 / 2475 & $-1.70$ [$-3.35$, $-0.05$] \\
$w=0.1$, seed 44 & Both scorable & 274 & 205 / 2466 & 165 / 2466 & $-1.62$ [$-3.40$, $+0.15$] \\
\bottomrule
\end{tabular}
\caption{Step-50 validation. Top: control then span, each on the same 279 products; failures are products without a scorable grid, with service failures in parentheses. Marginal panel counts are shown for the two original comparisons. Bottom: product pairs with nine scores per arm; the \textsc{add} subset requires both policies to retrieve again. Low means a training-judge score below 75.8. Differences are span minus control in percentage points, and 95\% bootstrap intervals resample paired products within each comparison.}\label{tab:validation}
\end{table*}

\paragraph{Sensitivity to incomplete scoring.}
We use $D=279\times9$ planned panel positions per arm. Let $\Delta L$ be the span-minus-control difference in counted low panels, and let $U_0$ and $U_w$ be the numbers of uncounted positions in the control and span arms. Assigning these positions to low or not low in the least and most favourable directions gives bounds
\[
 [ (\Delta L-U_0)/D,\ (\Delta L+U_w)/D ].
\]
We use the marginal counts where available and leave all positions outside jointly scorable pairs unassigned for seeds 43 and 44. The bounds in percentage points are $[-12.66,+3.46]$ at $w=0.5$ and $[-2.79,-0.28]$, $[-3.11,-0.24]$, and $[-3.39,+0.20]$ at $w=0.1$ for seeds 42, 43, and 44, respectively. The equal-seed mean at $w=0.1$ is bounded by $[-3.09,-0.11]$ points. These are bounds under extreme assignments, not confidence intervals.

\section{Judge Calibration and Rescoring}
\label{app:judge}
The first judge pass describes shot, subject, background, people and on-image text without seeing the plan. The second pass compares these observations to the fields requested for the corresponding panel. The subject, background, shot and person weights are 0.50, 0.20, 0.15 and 0.15; quoted text is checked separately by character-bigram coverage. Unobservable narrative intent is excluded. The cell minimum and soft worst-cell error expose failures that averaging over nine panels can hide.

Before switching model families we tested six held-out artifacts. Rotating plan fields by four panels preserves subject matter while breaking position; using another product's plan is the easier negative. The required mean margins were at least 20 points on both negatives, with respective per-item hit rates at least 70\% and 90\%. On the 100-point scale, the GPT-family judge yielded a positive-pair mean of 97.9 and margins of 43.6 (rotation) and 86.0 (other product), with a 100\% hit rate for each negative. Its repeat-measurement standard deviation on worst-panel similarity was 1.0, below the pre-specified ceiling of 1.5. The check confirms judge sensitivity on all six held-out artifacts.

\begin{table}[ht]
\centering\small
\begin{tabular}{@{}lrr@{}}
\toprule
Measure & $0.5-0$ & $0.1-0$\\
\midrule
Matched products & 182 & 211\\
\midrule
Training judge: mean & $+1.36$ & $+0.98$\\
Training judge: worst & $+3.84$ & $+1.83$\\
Training judge: $<75.8$ (pp) & $-2.63$ & $-2.05$\\
\midrule
GPT-family judge: mean & $+1.42$ & $+0.58$\\
GPT-family judge: worst & $+3.75$ & $+1.64$\\
GPT-family judge: $\leq70.9$ (pp) & $-1.53$ & $-1.37$\\
GPT-family judge: $<83.0$ (pp) & $-2.93$ & $-0.79$\\
GPT-family judge: soft error & $-0.0136$ & $-0.0089$\\
\bottomrule
\end{tabular}
\caption{Mean credit-minus-control differences on the same outputs under both judges. Each column matches by build and product, requiring a second addition and nine scores from each judge for both arms. Mean and worst are similarity points; cutoff rows give differences in low-panel rates, in percentage points (pp).}
\label{tab:rescore}
\end{table}

The 70.9 cutoff retains the threshold of the archived cross-family analysis; 83.0 is the tenth percentile from an earlier three-run GPT-family rescoring pool. We keep the product pairs fixed across cutoffs. Using the same exact paired-product bootstrap, the GPT-family low-panel differences have 95\% intervals of $[-2.69,-0.43]$ and $[-2.74,-0.16]$ points at 70.9, and $[-5.74,-0.06]$ and $[-3.42,1.90]$ points at 83.0. These comparisons are item-level.

\section{Blind Evaluation and Decision Rules}
\label{app:blind}
\label{app:prereg}
\paragraph{Lower-weight comparison across seeds.}
At step 50, we paired $w=0.1$ and seed-matched $w=0$ grids for the same 180 products at seeds 42, 43, and 44. All 180 products had a valid rendering from both policies at all three seeds; the comparison does not require both policies to add a reference. We split the products into three sets of 60 and rotated their assignment to seeds across reviewers (Table~\ref{tab:blind-low}). Each reviewer saw every product once, with 60 pairs per seed. Reviewers chose a preferred grid or marked a tie without knowing the arms. Each product--seed pair received one judgment. We average $W/(W+L)$ and $(W+T/2)/(W+L+T)$ equally across reviewers. Per seed, the non-tie rates are 68.6\%, 66.7\%, and 64.1\% (Wilson 95\% CIs 59.9--76.1\%, 57.9--74.4\%, and 55.1--72.2\%; 180 products each), with an equal-seed mean of 66.4\%. We report the lower-weight counts descriptively alongside the pre-specified higher-weight comparison.

\begin{table}[!htb]
\centering\small
\setlength{\tabcolsep}{2pt}
\begin{tabular*}{\columnwidth}{@{\extracolsep{\fill}}lcccc@{}}
\toprule
Rater & Seed 42 & Seed 43 & Seed 44 & Total \\
\midrule
R1 & A $31{:}10{:}19$ & B $30{:}10{:}20$ & C $28{:}11{:}21$ & $89{:}31{:}60$ \\
R2 & B $26{:}15{:}19$ & C $25{:}16{:}19$ & A $22{:}16{:}22$ & $73{:}47{:}60$ \\
R3 & C $28{:}14{:}18$ & A $27{:}15{:}18$ & B $25{:}15{:}20$ & $80{:}44{:}56$ \\
All & $85{:}39{:}56$ & $82{:}41{:}57$ & $75{:}42{:}63$ & $242{:}122{:}176$ \\
\bottomrule
\end{tabular*}
\par\smallskip
\begin{tabular*}{\columnwidth}{@{\extracolsep{\fill}}lccc@{}}
\toprule
Reviewer & Non-tie [95\% CI] & $p$ & Ties as half \\
\midrule
R1 & 74.2\% [65.7, 81.2] & $<0.0001$ & 66.1\% \\
R2 & 60.8\% [51.9, 69.1] & 0.0221 & 57.2\% \\
R3 & 64.5\% [55.8, 72.4] & 0.0016 & 60.0\% \\
Mean & 66.5\% & --- & 61.1\% \\
\bottomrule
\end{tabular*}
\caption{Blinded preference at $w=0.1$. Counts are wins for credit ($W$), wins for control ($L$), and ties ($T$). A--C are 60-product sets. Wilson intervals and two-sided exact binomial tests use each reviewer's non-tied responses.}
\label{tab:blind-low}
\end{table}

\paragraph{Original higher-weight comparison.}
For the $w=0.5$ assessment, we specified the click question, non-tie denominator, exact two-sided test and 58\% threshold before voting. We specified judge checks before rescoring. Both step-50 policies had to make a legal addition and render successfully. A fixed seed selected 180 eligible products with randomized order and side. The original reviewer saw equal-height grids and product titles, with arms hidden, and assessed click intent, coherence and visible defects. Click and coherence comparisons allowed ties; only asymmetric defect reports entered the paired count.

Three blinded reviewers assessed those same 180 pairs. Their win:loss:tie counts were $93{:}36{:}51$, $90{:}35{:}55$, and $92{:}40{:}48$. The original reviewer's non-tie preference of 72.1\% (Wilson 95\% CI 63.8--79.1\%; $p<10^{-4}$) met the pre-specified rule of at least 58\% and $p<0.05$. The original reviewer also favoured credit on coherence (107 vs.\ 32) and attributed visible defects to credit in five pairs and to control in sixteen ($p=0.0266$). Equal reviewer weights give mean shares of 50.9\%, 20.6\%, and 28.5\%. Mean non-tie preference is 71.3\% (72.1\%, 72.0\%, and 69.7\% by reviewer), or 65.2\% with ties counted as half a win.

In a separate longitudinal comparison of steps 0 and 50 under the earlier reward configuration, reviewers chose the trained output 75 times, the initialization 52 times, and tied 53 pairs; visible defects were attributed to the trained and initial outputs in 7 and 19 pairs, respectively ($p=0.029$).

\section{Text-Only Branch Audit on HotpotQA}
\label{app:hotpotqa}
\textbf{Data and actions.} We select 800 training and 128 development questions from English HotpotQA distractor (Parquet revision \texttt{1908d6a}, CC BY-SA 4.0) by seeded hash (20261211 and 20261212), excluding shared IDs and normalized question text. Three training candidates lack four distinct nonempty passages and are skipped. Within-question BM25 ($k_1=1.2$, $b=0.75$) ranks titles and passages without gold answers or supporting facts. The decision prompt shows the top passage and the next three titles, with candidate slots assigned by hash. Single-token digits 0--3 encode \textsc{stop} and \textsc{add} 1--3. The answer prompt shows only the question and retrieved passages, capped at 1,200 characters each. This is a fixed-candidate adaptation of the distractor setting.

\textbf{Training.} The four runs share a Qwen3.5-9B start and use rank-16 LoRA ($\alpha=32$, zero dropout) on the full-attention query, key, value, and output projections. Each run takes 50 AdamW steps on eight H20 GPUs (16 new questions per batch, learning rate $10^{-5}$, zero weight decay, gradient clipping at 1). Seeds vary initialization, question order, and training answer samples, not question membership or candidate slots. We normalize the four single-token action logits to obtain $\ptil_a$. Two answers per action are sampled at temperature 1, without top-$k$ or nucleus filtering, up to 32 new tokens. The first line after stripping whitespace is scored by normalized token F1. We use the detached weights and contrasts in Equations~\ref{eq:vb}--\ref{eq:agen} for one on-policy update per batch instead of the layout PPO objective. The update uses normalized action log probabilities and mean generated-token log probabilities for each answer. Constant-reward groups have zero advantage; all 50 updates are nonzero in every run.

\begin{table}[t]
\centering\small
\begin{tabular}{@{}crrrl@{}}
\toprule
Seed & Early & Late & $\Delta$ & 95\% CI \\
\midrule
42 & 1.810 & 1.378 & $-0.432$ & $[-0.582,-0.277]$ \\
43 & 1.816 & 1.368 & $-0.448$ & $[-0.588,-0.306]$ \\
44 & 1.818 & 1.354 & $-0.464$ & $[-0.600,-0.327]$ \\
45 & 1.821 & 1.391 & $-0.429$ & $[-0.573,-0.284]$ \\
\midrule
Mean & 1.816 & 1.373 & $-0.443$ & -- \\
\bottomrule
\end{tabular}
\caption{Effective branch count on the same 128 HotpotQA questions. Early averages steps 5 and 10; late averages steps 45 and 50. Paired bootstrap intervals resample questions within each run. The final row weights seeds equally.}
\label{tab:hotpotqa}
\end{table}

\textbf{Audit.} Each checkpoint (0, 5, 10, 45, 50) generates 1,024 forced answers with fixed questions, candidate slots, and per-question sampling seeds. All action argmaxes are legal in the full vocabulary; no answer is empty, and at most 1.3\% reach the token cap per checkpoint. We average checkpoints within each window per question, then bootstrap the paired differences (10,000 draws per run). Late $K_{\rm eff}$ is lower for 80 of 128 questions in all seeds. A retrospective subset with nonconstant answer rewards at all four window checkpoints contains 68--70 questions per seed and shows declines of 0.648--0.681. Thus the pattern also appears outside equal-reward groups.

\textbf{Offline F1 decomposition.} For each action and early--late checkpoint pair, split the change in $pq$ into changing its probability $p$ at mean F1 $q$ and changing $q$ at mean $p$. Summing actions and averaging pairs, questions, and seeds gives $+0.052$ for reweighting and $-0.001$ for conditional F1.

\section{The Layout Task: Reference Graph, Menu Scoring and Panel Slots}
\label{app:task}
A reference is a cluster of historical $3\times3$ advertising grids that share a creative treatment; its examples describe how a grid was staged, and its aggregate impressions and clicks describe its history. Of 9,094 source clusters, 2,812 matched the target retail format. After removing entries without a usable generation specification, the retrieval graph contained 2,806 clusters in 239 second-level categories and 213 attribute values. Seven clusters have a specification but no attribute edges and remain reachable by category. Each cluster belongs to one category and links to several attributes; two clusters can share an attribute without sharing a category. Products enter as queries rather than preassigned clusters.

\paragraph{Menu scoring.}
For a product $x$ and a selected set $S$, the tool retrieves own-category clusters and other-category clusters reached through shared attributes. On the second turn it also follows attributes of the first selected reference, so a different first choice yields a different second-turn menu. A candidate $c$ is scored as
\begin{equation}
\begin{aligned}
 f(c\mid x,S)={}&\sum_{v\in V(x)\cap V(c)} d_v\,\omega_{cv}+0.3h_c\\
 &+0.4\,\mathrm{gain}(c\mid x,S)\\
 &-0.5\,\mathrm{red}(c,S).
\end{aligned}
 \label{eq:menu}
\end{equation}
where $V(\cdot)$ is an attribute set, $d_v$ is the type weight times $\log(|\mathcal C|/\deg v)$ for cluster set $\mathcal C$, and $\omega_{cv}$ is the stored cluster--attribute edge weight. The hit score $h_c$ ranks smoothed historical click-through rate within category, falling back to a global rank in categories with fewer than three clusters. Gain counts target selling points not yet covered that $c$ could express, and redundancy is the Jaccard overlap with the attributes already selected. After scoring, the tool samples up to three own-category and four cross-category entries by a softmax over the score (temperature 0.3) and draws them with a seed derived from the product, turn and graph version. It shuffles menu labels, displays only paths to selectable entries, and annotates each entry with its source, new and redundant attributes, the slots the target could fill and the selling points it would newly cover. \textsc{stop} is offered only on the second turn, and labels such as \texttt{a3} are local to each menu.

\paragraph{Slots.}
Each reference example is rewritten as a global specification (lighting, palette, layout, narrative order) and nine panel records; product-specific descriptions are replaced by eleven named slots: main product, local part, material or process, specification variants, accessories or set, physical form or state, use, effect or mechanism demonstration, claim text, staging props, and brand mark. Shot, lighting and narrative order remain free text. For the target, the extractor records a value together with its evidence: the title, a fact field, or a numbered product-photo caption. A slot without evidence stays empty, and the plan uses one of four instructions for an unavailable slot: recast a supported detail of the same kind, use a text panel, use a plain product shot, or drop the borrowed idea; all four retain the panel. Slot availability is shown to the planner as context, while candidate eligibility and ranking follow Equation~\ref{eq:menu}.

\section{Matched-Comparison Artefact Readouts and the Stopping Rule}
\label{app:artifact}
The three-arm comparison in Section~\ref{sec:decision} also recorded automated readouts of the finished grid. Table~\ref{tab:artifact} reports them with the decision counts of Table~\ref{tab:arms}. The arm named C is DC-GRPO; A and B are the independent-sampling controls described in Section~\ref{sec:decision}.

\begin{table}[t]
\centering\small
\setlength{\tabcolsep}{3.5pt}
\begin{tabular}{@{}lrrr@{}}
\toprule
Readout & A: GRPO & B: $5\times$ & C: DC-GRPO\\
\midrule
\multicolumn{4}{@{}l}{\textit{All 279 validation products}}\\
Mean return & 0.05294 & 0.07212 & 0.05728\\
Stop after one ref. & 0 & 0 & \textbf{47}\\
Mean refs. per product & 2.00 & 2.00 & 1.83\\
Failures (service) & 7 (6) & 2 (0) & 5 (3)\\
\midrule
\multicolumn{4}{@{}l}{\textit{Same 265 products scorable in all arms}}\\
Plan--image error $\downarrow$ & 0.12531 & 0.11081 & 0.11717\\
Click-model score $\uparrow$ & 0.53766 & 0.54187 & 0.50764\\
\bottomrule
\end{tabular}
\caption{Automated readouts of the matched comparison after 50 updates. Mean return includes failed rows. The bottom block uses raw automated scores for products with a successful grid and both scores in every arm. Click-model scores come from a frozen offline predictor.}
\label{tab:artifact}
\end{table}

The C--A mean return difference is $+0.00434$ (95\% paired-product bootstrap interval $[-0.01146,0.01991]$) over all 279 products and $-0.00063$ on the 267 products successful in both arms. B has the highest mean return and the fewest failures at update 50; its curve stays below A from updates 10 to 40, and like A it stops on no product. On the 265 products jointly scorable in all arms, C has lower plan--image error than A (0.11717 vs.\ 0.12531), while its click-model score is the lowest of the three arms (0.50764 vs.\ 0.53766 for A and 0.54187 for B). We treat these automated readouts as auxiliary and draw no preference conclusion from them. They do show that the recovered stopping decision is not accompanied by an advantage on the frozen engagement proxy.

\paragraph{Resume and evaluation noise.}
After an interrupted launch, C resumed from update 40. The resumed evaluation of that checkpoint returned 0.05536, whereas the pre-interruption evaluation of the same weights returned 0.04778; the difference, 0.00758, is of the same order as the C--A differences in Table~\ref{tab:artifact}. We therefore do not read return differences below this scale. At update 50, C exceeded A by more than 0.02 on 98 products, tied (within 0.02) on 80 and fell below on 101.

\paragraph{Early reward settings.}
In the matched comparison, a selection can earn a retrieval-gain score (weight 0.05). At turn two a rule favours stopping when the target's recorded selling points are covered, or adding a reference that covers new ones (weight 0.05), and adding incurs an attribute-overlap penalty (weight 0.05). The terminal score rewards the whole-grid engagement proxy (0.20) and penalises plan--image error (0.50), an extra reference (0.02), copying (0.50), structure and prompt-format violations (0.10 each), and missing slots, missing selling points and excess length (0.05 each). The plan--image error combines mean dissimilarity over judged panels with a penalty for distinct judge-flagged factual discrepancies, capped at 1. The terminal component is floored at $-0.4$ for a legal plan and set to $-0.5$ on a gate failure; the total also includes any recorded process scores. These weights differ from those of the span-credit runs in Section~\ref{sec:span}; the stopping-heuristic term is the one removed in the offline attribution of Section~\ref{sec:decision}.

\paragraph{The stopping rule.}
The rule used for the second-turn comparison in Section~\ref{sec:decision} scores the fraction of target selling points newly covered minus the candidate's attribute Jaccard overlap with the first reference, the same two quantities as the turn-two heuristic in the reward. Conditions were matched on addition count using 40 development products, and the cutoff was frozen before the test set was read. On 200 held-out products the policy and the rule disagreed on 13: ten were policy \textsc{stop} with rule \textsc{add} and three the reverse. Both plans of one product in the former group failed the pre-render check, leaving 12 disagreement pairs (nine policy stop, three rule stop). Among the nine policy-stop pairs, all nine rendered policy grids covered the product's selling-point checklist, compared with four of the nine rule grids. In the three reverse pairs, both grids covered the checklist for one product and neither did for the other two. Three review forms agreed on every grid's coverage. The pairs were selected after thresholding and this comparison is exploratory; it involves 12 products and no preference test.

\paragraph{Naturally sampled alternatives.}
At training updates 41--50, C logged 160 groups: 83 constructed and 77 sampled independently. We match the 77 natural groups to A by product and update. Two attempts are counted as alternatives if they use different unordered reference sets, have different plan text, and record distinct output paths for successfully rendered and scored grids. Among the eight attempts per group, A meets this test in 67 groups and C in 53. The difference is consistent with C's higher stopping rate: stopping after one reference removes the second reference that would otherwise generate distinct unordered sets. On the 43 groups where all eight attempts are valid in both arms, the totals are 39 for A and 33 for C.

\end{document}